\documentclass{TEAI}
\usepackage{helvet}
\usepackage{tabularx}
\hypersetup{pdftitle={Obs2Act: Co-Evolving Reusable Tools and Task Experience from Structured Execution Feedback},pdfauthor={Weiyao Zhang, Guojin Zhong, Yue Han, Qirong Wen, Yunbo Tao, Shikun Yang, Conghan Yue, Xingsong Ye, Zhineng Chen}}

\title{Obs2Act: Co-Evolving Reusable Tools and\\
Task Experience from Structured Execution Feedback}
\ifdefined\mymaketitle
\author[1,*]{Weiyao Zhang}
\author[1,*]{Guojin Zhong}
\author[1]{Yue Han}
\author[1]{Qirong Wen}
\author[1]{Yunbo Tao}
\author[1]{Shikun Yang}
\author[1]{Conghan Yue}
\author[1]{Xingsong Ye}
\author[1,\dagger]{Zhineng Chen}
\affiliation[1]{Institute of Trustworthy Embodied AI, Fudan University}
\contribution{{\small\email{zhangweiyao25@m.fudan.edu.cn}\quad \email{zhinchen@fudan.edu.cn}}}
\abstract{Reusing execution experience is valuable in embodied manipulation because it lets agents improve across episodes without exploring from scratch.
However, existing agentic methods mostly summarize past trajectories as text while keeping sensing and control primitives fixed, leaving agents unable to compute 3D geometry or contact criteria across vision, tactile, and force feedback.
In long-horizon manipulation, raw multi-turn visual logs also inflate context and obscure whether failures stem from upstream planning errors or local perceptual defects.
Here we present Obs2Act, a co-evolution framework that separates execution experience by function into a text memory for task strategies and validated, self-checking executable tools for perception.
During execution, a shared Blackboard records the goal, key observations, decision, actions, and verification outcome of each subtask, forwarding compact state cues instead of multi-image histories.
After each episode, a retrospective review traces across these records to distill planning shortfalls into text lessons and guide a tool maker to consolidate or repair perception tools.
Across three real-robot tasks, three co-evolution rounds improve overall success by 40 percentage points and reduce amortized tokens per successful trial by 44.3\% over a text-memory baseline.
Once frozen, the evolved stores maintain robustness under camera and object shifts, transfer zero-shot to unseen visuotactile tasks, and raise Qwen3.8 Flash Next success by 60 percentage points on contact-rich insertion.
Furthermore, structured Blackboard handoff reduces context input tokens by over 80\% without losing failure-attribution or occluded-state accuracy.
These findings indicate that coupling symbolic strategic memory with programmatic perception allows embodied agents to accumulate and generalize manipulation skills without parameter updates.
}
\else
\author{Weiyao Zhang$^{*}$, Guojin Zhong$^{*}$, Yue Han, Qirong Wen, Yunbo Tao, Shikun Yang, Conghan Yue, Xingsong Ye, Zhineng Chen$^{\dagger}$}
\affiliation{Institute of Trustworthy Embodied AI, Fudan University}
\email{zhangweiyao25@m.fudan.edu.cn, zhinchen@fudan.edu.cn}
\fi

\begin{document}
\maketitle
\ifdefined\mymaketitle
\begingroup
\renewcommand{\thefootnote}{}
\footnotetext{$^{*}$Equal contribution.\quad $^{\dagger}$Corresponding author.}
\endgroup
\else
\begin{abstract}
Reusing execution experience is valuable in embodied manipulation because it lets agents improve across episodes without exploring from scratch.
However, existing agentic methods mostly summarize past trajectories as text while keeping sensing and control primitives fixed, leaving agents unable to compute 3D geometry or contact criteria across vision, tactile, and force feedback.
In long-horizon manipulation, raw multi-turn visual logs also inflate context and obscure whether failures stem from upstream planning errors or local perceptual defects.
Here we present Obs2Act, a co-evolution framework that separates execution experience by function into a text memory for task strategies and validated, self-checking executable tools for perception.
During execution, a shared Blackboard records the goal, key observations, decision, actions, and verification outcome of each subtask, forwarding compact state cues instead of multi-image histories.
After each episode, a retrospective review traces across these records to distill planning shortfalls into text lessons and guide a tool maker to consolidate or repair perception tools.
Across three real-robot tasks, three co-evolution rounds improve overall success by 40 percentage points and reduce amortized tokens per successful trial by 44.3\% over a text-memory baseline.
Once frozen, the evolved stores maintain robustness under camera and object shifts, transfer zero-shot to unseen visuotactile tasks, and raise Qwen3.8 Flash Next success by 60 percentage points on contact-rich insertion.
Furthermore, structured Blackboard handoff reduces context input tokens by over 80\% without losing failure-attribution or occluded-state accuracy.
These findings indicate that coupling symbolic strategic memory with programmatic perception allows embodied agents to accumulate and generalize manipulation skills without parameter updates.

\end{abstract}
\noindent{\small $^{*}$Equal contribution.\quad $^{\dagger}$Corresponding author.}\par\medskip
\fi
\begin{figure}[!ht]
    \centering
    \includegraphics[width=\linewidth]{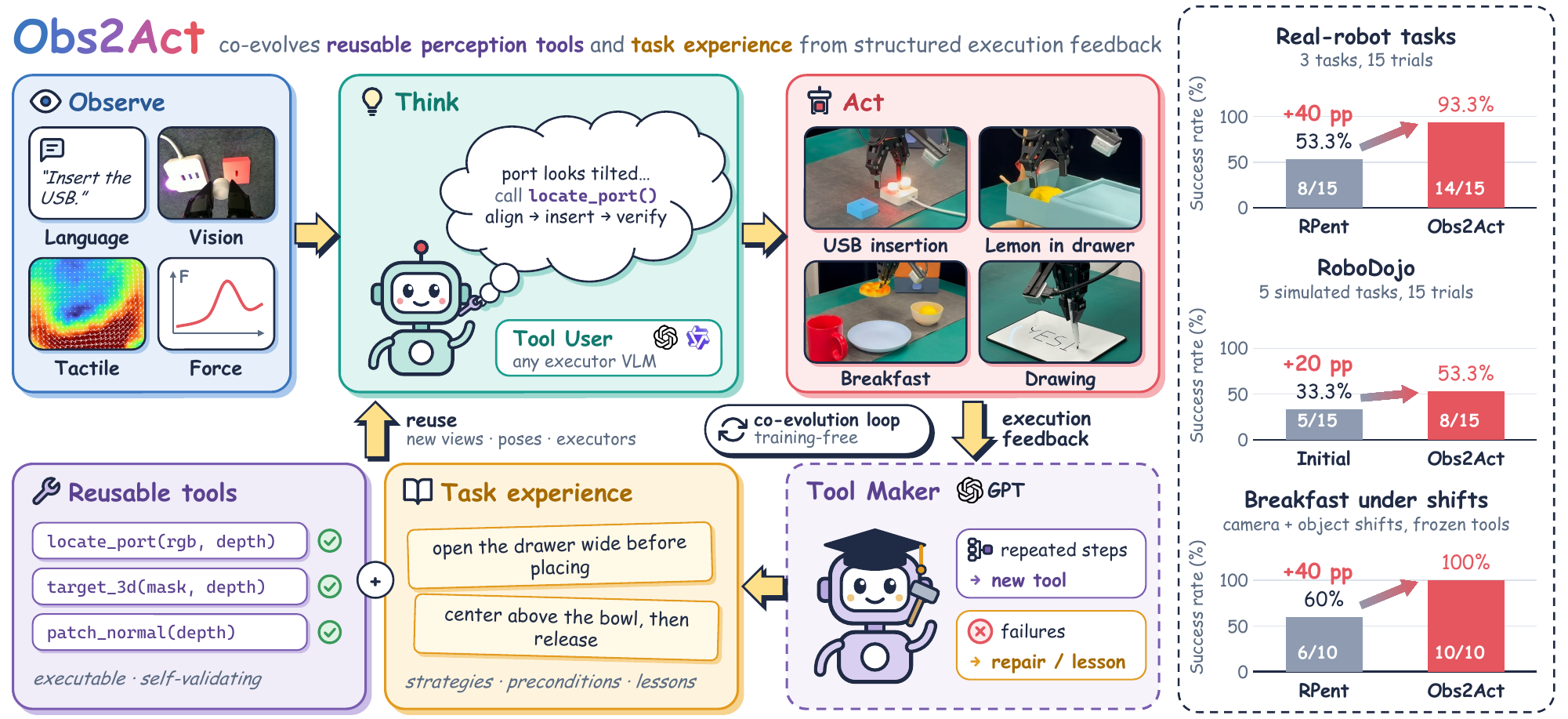}
    \caption{\textbf{Obs2Act co-evolves reusable perception tools and task experience from structured execution feedback.} \emph{Left:} the execution agent operates as a tool user that reasons over language, vision, tactile, and force observations to act on the robot. A tool maker (GPT-6 Astra) reviews the resulting execution records, consolidating recurring perception chains into executable tools and routing failures into tool repairs or task-level lessons. Once frozen, both stores transfer without weight updates across camera viewpoints, object layouts, and a lighter executor (Qwen3.8 Flash Next). \emph{Right:} task success rates across three real-robot tasks against RPent (Harness VLA~\cite{zhang2026harnessvla}) after three evolution rounds, across five RoboDojo tasks against the initial configuration (Initial), and on real-robot breakfast preparation with frozen stores under camera and object displacements.}%
    \label{fig:teaser}%
\end{figure}

\section{Introduction}
\label{sec:intro}

Visuomotor~\cite{chi2023diffusion,ghosh2024octo}, vision-language-action (VLA)~\cite{brohan2023rt2,kim2024openvla,black2025pi0}, and world-action (WAM)~\cite{ye2026dreamzero} models learn manipulation skills from large-scale robot and video datasets.
However, these policies remain brittle when execution encounters unfamiliar states, shifted viewpoints, or contact disturbances~\cite{zhou2026liberopro2,chen2026robodojo}.
Multimodal coding agents~\cite{chu2026openrua} follow a complementary paradigm by inspecting live vision, tactile, and force streams, reasoning over task progress, and commanding the robot through programmatic interfaces.
Online reasoning supports error recovery, yet grounding multimodal observations from scratch in every episode incurs repeated sensor queries and exploratory motions.
Harness VLA~\cite{zhang2026harnessvla}, released as the open-source Recursive Physical Agent (RPent), retains lessons across episodes in persistent text memory while keeping its sensing and control primitives fixed.

Natural-language memory captures high-level task strategies, such as opening a drawer wider before object placement, yet cannot specify how to compute an insertion axis from depth or determine contact states from force and tactile feedback.
Our USB-insertion experiments reflect this limitation.
An initial configuration without prior experience failed all five trials, and RPent likewise failed all five trials after accumulating three rounds of text memory.
Over the same three rounds, our approach succeeded in four of five trials by combining an evolved port-localization tool with force-verified socket contact.
We therefore hypothesize that execution experience transfers more reliably when separated by function.
High-level strategies, preconditions, and failure lessons remain in text, whereas perceptual computations are compiled into executable tools that validate their own outputs.

Evolving such tools from execution feedback requires attributing each failure to its underlying cause.
When a gripper collides with a drawer rim during lemon placement, the failure may stem from an insufficient drawer opening in an earlier subtask or from a localization tool sampling depth inside a gap.
Raw multi-turn transcripts bury the decisive measurements among dozens of images, and inspecting only the final failing step rarely separates the two causes.
Misattribution then leads an agent either to overwrite a functioning tool or to append a vague text reminder for an underlying code defect.

Here we present \textbf{Obs2Act} (Fig.~\ref{fig:teaser}), an agentic framework that co-evolves a Tool Library and an Experience Memory from structured execution records.
During execution, a shared Blackboard logs one compact record per subtask that links its goal, key observations, decision, actions, and verification outcome.
Following each episode, a retrospective review traces failures and recurring perception routines across these records.
The review distills task-level lessons into the Experience Memory and directs a tool maker (GPT-6 Astra) to synthesize or repair perception tools, retaining updates only after validation.
After three evolution rounds, both stores are frozen and deployed without further modification.

Our main contributions are threefold.
\begin{itemize}
    \item We propose Obs2Act, an agentic dual-loop framework for multimodal manipulation that co-evolves executable perception tools and distilled task experience across vision, tactile, and force feedback.
    \item We introduce a structured Blackboard and retrospective cross-subtask routing mechanism that compresses online context handoff and separates perceptual-tool defects from upstream strategic shortfalls.
    \item Across real-robot tasks spanning multi-stage manipulation and precision insertion, Obs2Act reuses evolved strategies and perception tools to outperform RPent by 40 percentage points (pp) in overall task success.
\end{itemize}

\section{Related Work}
\label{sec:related_work}

\paragraph{Robot control through code}
Foundation models ground instructions in affordances~\cite{ichter2023saycan}, synthesize robot control programs~\cite{liang2023codeaspolicies,singh2023progprompt}, and guide motion planners through 3D value maps~\cite{huang2023voxposer}, relational keypoints~\cite{huang2025rekep}, or visual marks~\cite{liu2024moka,nasiriany2024pivot}.
Recent coding agents interface with ROS~2 directly in OpenRUA~\cite{chu2026openrua}, benchmark action abstraction levels in CaP-X~\cite{fu2026capx}, and refine code policies using demonstrations and simulation in ACE-CaP-0~\cite{acecap2026acecap0}.
Unlike per-episode code generators, Obs2Act compiles recurring perception chains from execution feedback into validated tools that transfer across episodes and executors.

\paragraph{Execution feedback and memory}
Closed-loop planners incorporate execution feedback~\cite{huang2023inner}, diagnose failures from multimodal summaries~\cite{liu2023reflect,duan2025aha}, and store verbal reflections~\cite{shinn2023reflexion} or human corrections~\cite{zha2024droc,christie2026memo} as text guidelines or code templates.
Operating without human intervention, our primary baseline Harness VLA (RPent)~\cite{zhang2026harnessvla} accumulates task-level and global text memory over fixed sensing and control primitives.
Whereas text-only memory leaves perceptual primitives unchanged, Obs2Act records per-subtask Blackboard entries to route strategic shortfalls into text lessons and perceptual failures into executable tool repairs.

\paragraph{Reusable tools and skills}
Voyager~\cite{wang2024voyager} expands an executable skill library through self-verification, LLMs as Tool Makers~\cite{cai2024toolmakers} pairs a frontier tool writer with a lighter user, and RRSI~\cite{xia2026rrsi} regularizes harness self-revision.
In robotics, LRLL~\cite{tziafas2024lrll}, ASPIRE~\cite{lu2026aspire}, and RoboSkill~\cite{xie2026roboskill} construct skill libraries from composable routines, program repairs, or text-and-code pairs, whereas Embodied Turing Machines~\cite{hu2026embodiedturing} and RoboRSI~\cite{wen2026roborsi} evolve stateful or hierarchical skill code.
In contrast, Obs2Act traces across structured subtask records to distinguish upstream planning errors from geometric defects in self-checking perception tools, then freezes both stores for zero-shot deployment across scene shifts and lighter executors.

\section{Method}
\label{sec:method}
\begin{figure}[!t]
    \centering
    \includegraphics[width=0.97\textwidth]{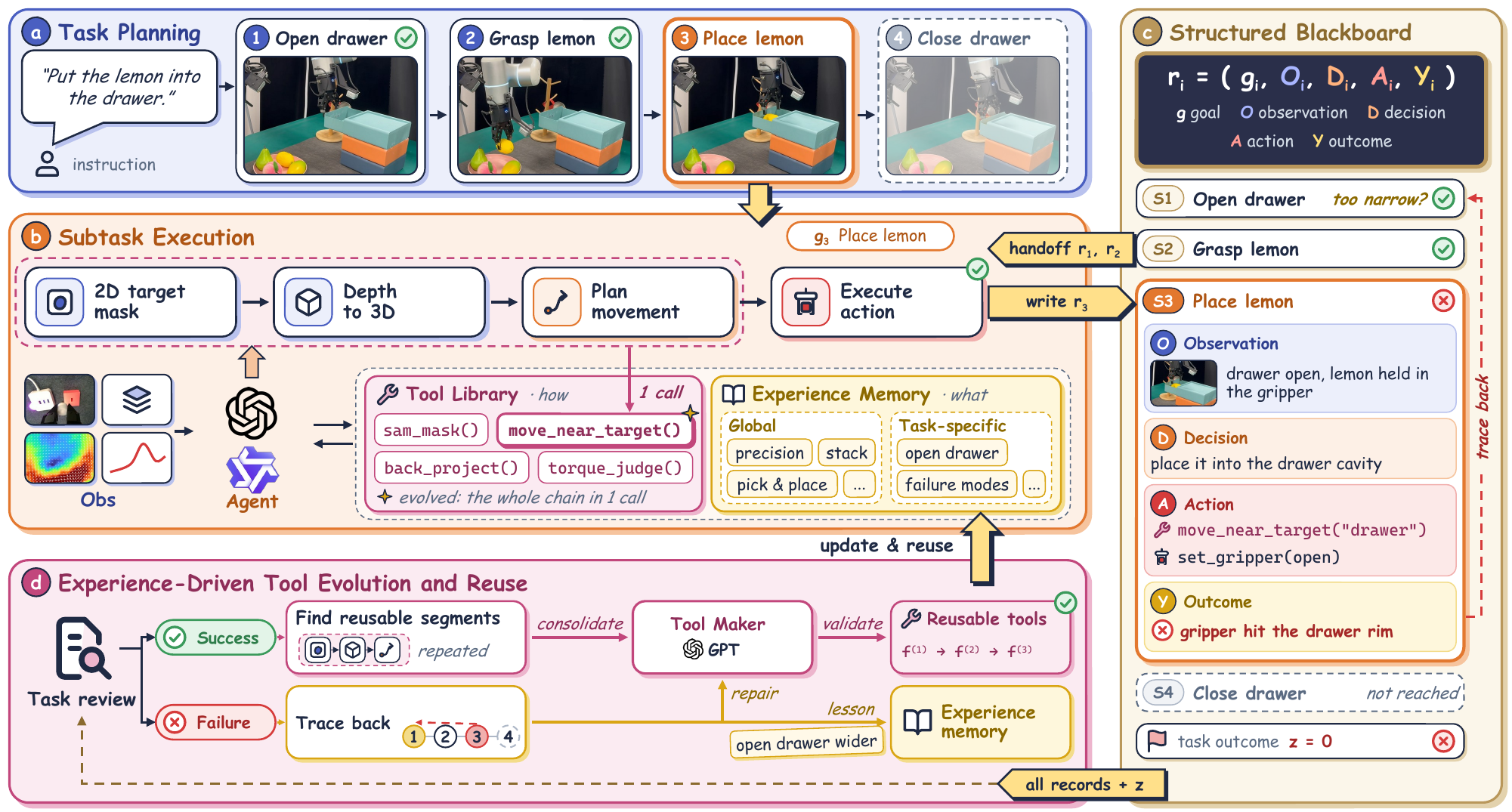}
    \caption{\textbf{Overview of Obs2Act on the lemon-in-drawer task.} (a) The agent decomposes the language instruction into ordered subtasks. (b) Each subtask is executed using Tool Library calls and Experience Memory guidance, where an evolved perception tool replaces a multi-step raw query chain with a single call. (c) Completing each subtask writes a structured Blackboard record $r_i$ that downstream subtasks receive in place of the full multi-turn transcript. (d) After the episode, retrospective review consolidates recurring routines into validated tools and attributes each failure either to a tool defect for repair or to an upstream strategic lesson. In the illustrated episode, an insufficient drawer opening in subtask 1 caused placement failure in subtask 3, routing the lesson ``open the drawer wider'' into the Experience Memory.}
    \label{fig:method_overview}
\end{figure}

\subsection{Problem Setting and Overview}
\label{sec:method_overview}

An execution agent built on a frozen multimodal foundation model carries out a language instruction $I$ on a physical or simulated robot through sensing and control interfaces.
At each interaction turn $t$, the agent receives observations $O_t$ comprising RGB images, depth maps, tactile readings, and force or proprioceptive measurements.
Across evolution rounds $k = 0, 1, \dots, K-1$, Obs2Act maintains two stores: a Tool Library $\mathcal{T}^{(k)}$ of executable perception functions and an Experience Memory $\mathcal{M}^{(k)}$ of task strategies, preconditions, and failure lessons.
In round $k$, the agent executes the task using $\mathcal{T}^{(k)}$ and $\mathcal{M}^{(k)}$ while logging structured Blackboard records, after which an episode review produces $\mathcal{T}^{(k+1)}$ and $\mathcal{M}^{(k+1)}$ (Fig.~\ref{fig:method_overview}).
After $K$ rounds ($K = 3$ in our experiments), we freeze $\mathcal{T}^{*} = \mathcal{T}^{(K)}$ and $\mathcal{M}^{*} = \mathcal{M}^{(K)}$ and deploy both stores without further updates.

\subsection{Subtask Execution with Blackboard Handoff}
\label{sec:agentic_execution}

Given $I$, the agent retrieves relevant global and task-specific entries from $\mathcal{M}^{(k)}$ and decomposes the task into ordered subtasks with goals $g_1, \dots, g_N$ (Fig.~\ref{fig:method_overview}a).
Within each subtask, retrieved experience specifies preconditions to enforce, such as centering above a receptacle prior to release, while tools in $\mathcal{T}^{(k)}$ compute the required 3D quantities (Fig.~\ref{fig:method_overview}b).
The agent invokes an evolved tool whenever one matches the subtask requirement and otherwise composes raw sensing queries, including 2D segmentation, depth lookup, and 3D back-projection.
For action execution, the agent commands end-effector pose increments, moves to computed target poses, or invokes a frozen VLA or WAM policy for compliant contact.
Following each action, it inspects updated observations to verify the intended physical state, such as whether a drawer opening accommodates the target object, and retries locally if verification fails.

Upon completing subtask $i$, the agent writes a structured record $r_i = (g_i, O_i, D_i, A_i, Y_i)$ to the shared Blackboard (Fig.~\ref{fig:method_overview}c).
Here $O_i$ indexes key observations selected from $O_t$ together with extracted measurements, and $D_i$ summarizes the agent's state interpretation and decision.
The field $A_i$ logs tool calls with their arguments and outputs alongside executed robot actions, while $Y_i$ records verification checks and the resulting physical outcome.
Subtask $i{+}1$ receives only the compact records $r_1, \dots, r_i$ and current live observations rather than the raw multi-turn transcript of earlier subtasks.

This handoff architecture yields three structural properties.
First, it bounds context growth because each subtask input omits images from preceding subtasks and scales with subtask count rather than with exploratory camera views.
Second, physical quantities required downstream, such as achieved drawer travel or in-hand object offset, propagate forward as explicit structured fields.
Third, the retrospective review in Sec.~\ref{sec:execution_memory} operates directly on these fields to separate upstream planning shortfalls from local tool defects.
We expect bounded context to particularly benefit lighter executors sensitive to long multi-image histories, and we evaluate offline handoff compression directly in Sec.~\ref{sec:experimental_results}.

\subsection{Retrospective Review and Routing}
\label{sec:execution_memory}
A binary episode outcome $z \in \{0, 1\}$ is too coarse to guide targeted updates.
A failed placement in subtask 3 may arise from an insufficient drawer opening in subtask 1, a pose-estimation error in subtask 3, or a transient grasp slip.
After each episode, GPT-6 Astra examines the full record sequence $r_1, \dots, r_N$ together with $z$ and routes each finding along one of three update paths (Fig.~\ref{fig:method_overview}d).
\begin{enumerate}
    \item \textbf{Tool consolidation.} Even when $z = 1$, if $A_i$ and $D_i$ reveal a chain of raw queries recurring across subtasks or episodes, such as segmentation, depth cropping, frame transformation, and approach-offset calculation, the review specifies a single callable tool to replace the chain.
    \item \textbf{Tool repair and refinement.} When comparing $O_i$, $A_i$, and $Y_i$ indicates that a tool returned corrupted geometry, missed an edge case, or triggered repeated re-queries, the tool maker revises its outlier filtering, validation, or recovery logic.
    \item \textbf{Experience update.} When tracing backward from a failure in $r_j$ identifies an upstream planning choice or a permissive completion check in an earlier record $r_i$, the resulting lesson enters $\mathcal{M}$ as a planning rule or verification criterion, such as ``open the drawer wider before placing.''
\end{enumerate}
Each review finding is treated as an evidence-grounded hypothesis rather than a guaranteed cause, and any revised tool is retained only after passing validation.

\subsection{Tool Evolution and Validation}
\label{sec:tool_evolution}

GPT-6 Astra also acts as the tool maker by translating review findings, relevant Blackboard records, and existing tool code into new or revised Python functions in $\mathcal{T}$.
Perception tools adhere to the interface $(p, v) = f(x, q)$.
From sensor inputs $x$, such as aligned RGB-D frames with camera intrinsics and extrinsics, and a query $q$, each tool computes action-ready quantities $p$ in the robot frame, including 3D positions, surface normals, or insertion axes.
The tool simultaneously returns a structured validity report $v$ containing confidence scores, inlier counts, or diagnostic failure reasons.
Certain tools further encapsulate perceptual estimation with motion execution, as illustrated by \texttt{move\_near\_target()} in Fig.~\ref{fig:method_overview}b.

Evolution of the port-localization tool during USB insertion illustrates how Blackboard records guide iterative refinement.
The initial version $f^{(1)}$ sampled depth at multiple image points surrounding the detected port face to estimate the face plane and slot edges, where superscripts denote tool versions rather than evolution rounds.
Records from failed insertions revealed that samples falling inside the recessed slot introduced depth discontinuities that tilted the fitted plane.
Version $f^{(2)}$ accordingly introduced a coplanarity check that rejected sample sets inconsistent with a single plane.
Subsequent records showed that rejecting the entire call and prompting the agent to resample incurred additional interaction turns.
Version $f^{(3)}$ instead filters recessed-slot outliers internally and re-estimates the port pose from remaining inliers, requesting new samples only when too few inliers survive.

A candidate tool replaces the active library entry only if it executes without runtime or interface errors and either resolves the targeted failure mode or lowers interaction turns and token cost without reducing task success.
Otherwise, the tool maker refines the implementation or explores an alternative formulation while retaining the last validated version.

Once frozen, the evolved stores support two forms of transfer.
First, because each tool computes poses online from live sensor observations and runtime camera parameters rather than memorized pixel coordinates, it remains valid when camera viewpoints or object positions shift.
Second, encapsulating geometric computation behind a concise callable interface allows a lighter executor, Qwen3.8 Flash Next, to invoke tools authored by GPT-6 Astra instead of deriving 3D geometry across repeated camera and segmentation turns (RQ3).

\section{Experiments}
\label{sec:experiments}
\setcounter{topnumber}{1}

We evaluate Obs2Act on physical hardware and two simulation benchmarks to address four research questions.
\begin{itemize}
    \item \textbf{RQ1:} Does co-evolving executable perception tools with text memory outperform text memory alone, and what distinguishes tasks that benefit from those that remain bottlenecked?
    \item \textbf{RQ2:} Why do frozen perception tools generalize more reliably than text memory across viewpoint shifts, object displacements, and unseen contact-rich tasks?
    \item \textbf{RQ3:} Can evolved perception tools bridge the execution gap for a lighter foundation model (Qwen3.8 Flash Next)?
    \item \textbf{RQ4:} Does structured Blackboard handoff preserve failure-attribution and occluded-state cues while compressing multi-turn context?
\end{itemize}

\subsection{Setup}
\label{sec:experimental_setup}

\subsubsection{Platforms and Baselines}
\begin{figure}[t]
    \centering
    \includegraphics[width=0.98\textwidth]{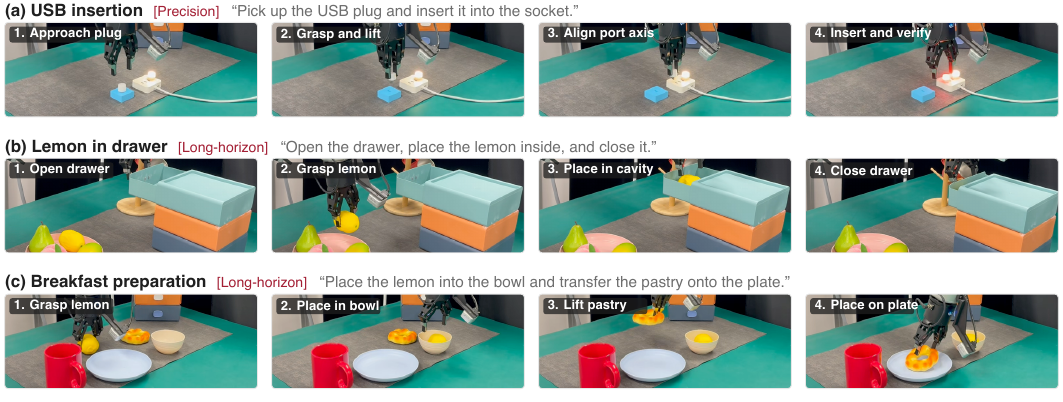}
    \caption{\textbf{Real-robot hardware setup and task execution sequences.} Using a Flexiv Rizon arm with a wrist-mounted RealSense D435 RGB-D camera and built-in force sensing, we evaluate (a) precision \emph{USB insertion} alongside two multi-stage tasks, (b) \emph{lemon in drawer} and (c) \emph{breakfast preparation}, each shown across four representative execution stages with its language instruction.}
    \label{fig:real_robot_tasks}
\end{figure}

Real-robot experiments use a Flexiv Rizon arm equipped with a wrist-mounted RealSense D435 RGB-D camera and built-in force sensing (Fig.~\ref{fig:real_robot_tasks}), while simulation experiments use RoboDojo~\cite{chen2026robodojo} and visuotactile UniVTAC~\cite{chen2026univtac}.
Under matched model backbones and interaction budgets, we compare \textbf{Initial} ($k{=}0$, raw primitives only), \textbf{RPent} (Harness VLA~\cite{zhang2026harnessvla}, three rounds of persistent text memory with fixed primitives), and \textbf{Obs2Act} (three rounds of tool-and-memory co-evolution followed by freezing).

\subsubsection{Tasks and Protocol}
Real-robot evaluation (GPT-6 Astra, low effort, $n{=}5$ trials per condition) spans precision \emph{USB insertion} (1,200~s limit, Fig.~\ref{fig:real_robot_tasks}a) and multi-stage \emph{lemon in drawer} (Fig.~\ref{fig:real_robot_tasks}b) and \emph{breakfast preparation} (2,000~s and 200-turn limits, Fig.~\ref{fig:real_robot_tasks}c).
RoboDojo evaluates five capability tasks across three layouts each and provides archived checkpoints for an offline Blackboard handoff ablation using independent Astra (high effort) question-answering sessions across seven failed trajectories and three completed-covering runs.
On UniVTAC (seeds 0--4, 60-response and 3,600~s limits), Astra (high effort) evolves a patch-geometry tool on \emph{inclined-hole insertion} for zero-shot transfer to held-out \emph{tube insertion} and \emph{key extraction} against two RPent batches.
We additionally compare initial ($k{=}0$) and three-round ($k{=}3$) Qwen3.8 Flash Next on UniVTAC tube insertion.
Online rollouts report success count, input-plus-output tokens (with cached UniVTAC input counted once), and elapsed time, whereas offline sessions report attribution or ordering accuracy and handoff input tokens (cached tokens included).

\subsection{Results}
\label{sec:experimental_results}

\begin{figure}[t]
    \centering
    \includegraphics[width=0.98\textwidth]{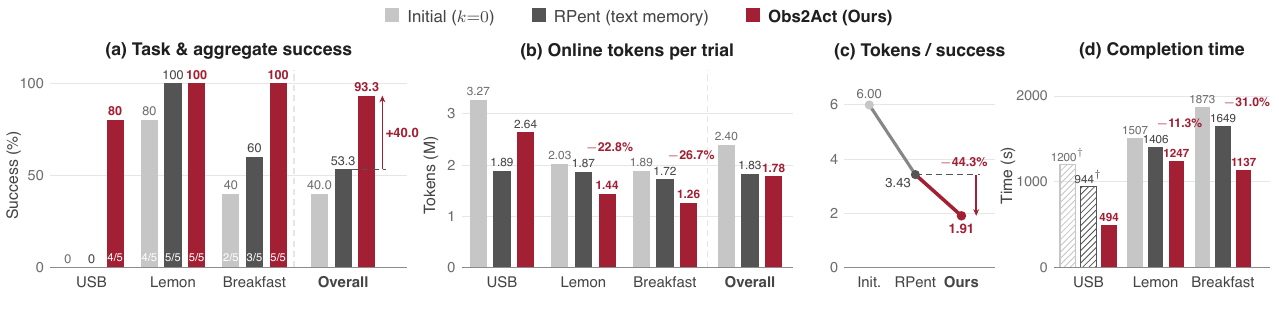}
    \caption{\textbf{Same-task co-evolution across three real-robot tasks (RQ1).} After three rounds ($n{=}5$ trials per task, $15$ overall), Obs2Act freezes its evolved tools and memory. (a) Per-task and aggregate success rates, with trial counts inside single-task bars. (b) Mean online tokens per trial. (c) Amortized tokens per successful trial across all 15 runs. (d) Completion time on successful runs, where hatched bars ($^\dagger$) on USB denote failed or timed-out runs ($0/5$ successes) excluded from speedup ratios.}
    \label{fig:rq1_realrobot}
\end{figure}

\begin{table}[!b]
\caption{Simulation results on RoboDojo~\cite{chen2026robodojo} and UniVTAC~\cite{chen2026univtac}. In (a), three layouts per task are evaluated before ($k{=}0$, Init.) and after three co-evolution rounds, with costs averaged over successful runs (`--' denotes $0/3$ successes). In (b), Obs2Act transfers a frozen patch-geometry tool evolved on inclined-hole insertion zero-shot across seeds 0--4, with costs averaged over valid runs including failures.}
\label{tab:sim_results}
\centering
\small
\renewcommand{\arraystretch}{1.1}
\setlength{\tabcolsep}{2.5pt}
\begin{tabularx}{\linewidth}{@{}l *{6}{>{\centering\arraybackslash}X}@{}}
\toprule
\multicolumn{7}{@{}l}{\emph{(a) RoboDojo capability breakdown (GPT-6 Astra, same-task evolution, RQ1)}} \\
 & \multicolumn{2}{c}{Successes} & \multicolumn{2}{c}{Tokens (M)} & \multicolumn{2}{c}{Time (s)} \\
\cmidrule(lr){2-3}\cmidrule(lr){4-5}\cmidrule(lr){6-7}
Task \emph{(Category)} & Init. & Ours & Init. & Ours & Init. & Ours \\
\midrule
Insert tubes \emph{(Precision)} & 1/3 & \textbf{3/3} & 5.47 & 10.22 & 1121 & 2314 \\
Align blocks \emph{(Open)}      & 1/3 & \textbf{3/3} & 2.09 & 3.44  & 443  & 988  \\
Cover blocks \emph{(Memory)}    & 0/3 & \textbf{1/3} & --   & 3.40  & --   & 744  \\
Stack bowls \emph{(General.)}   & \textbf{2/3} & 1/3 & 6.00 & 5.18  & 984  & 1736 \\
Put bottles \emph{(Long-Hor.)}  & \textbf{1/3} & 0/3 & 4.41 & --    & 793  & --   \\
Overall \emph{(SR: 33.3$\rightarrow$\textbf{53.3\%})} & 5/15 & \textbf{8/15} & 4.79 & 6.20 & 865 & 1548 \\
\bottomrule
\end{tabularx}
\par\medskip
\begin{tabular*}{\columnwidth}{@{\extracolsep{\fill}}l l r r r r@{}}
\multicolumn{6}{@{}l}{\emph{(b) Held-out UniVTAC cross-task reuse (GPT-6 Astra, frozen tool, RQ2)}} \\
\midrule
Task & Method & Succ. & SR (\%) & Tok. (M) & Time (s) \\
\midrule
Tube insert. & RPent (init.\ / rep.)     & 4/5 / 3/5 & 70.0$^\ast$ & 0.73$^\ast$ & \textbf{311.5}$^\ast$ \\
             & \textbf{Obs2Act} & \textbf{4/5} & \textbf{80.0} & \textbf{0.67} & 362.3 \\
Key extract. & RPent (init.\ / rep.)     & 2/5 / 5/5 & 70.0$^\ast$ & 1.09$^\ast$ & 366.8$^\ast$ \\
             & \textbf{Obs2Act} & \textbf{4/5} & \textbf{80.0} & \textbf{0.68} & \textbf{258.1} \\
Overall      & RPent (init.\ / rep.)     & 6/10 / 8/10 & 70.0$^\ast$ & 0.91$^\ast$ & 339.2$^\ast$ \\
             & \textbf{Obs2Act} & \textbf{8/10} & \textbf{80.0} & \textbf{0.68} & \textbf{310.2} \\
\bottomrule
\end{tabular*}
\par\vspace{1.5pt}\parbox{\columnwidth}{\small $^\ast$Pooled across two 5-seed RPent batches (initial tokens: 0.92M, 356.5\,s; repeat: 0.90M, 321.9\,s).}
\end{table}

\noindent\textbf{Text memory alone fails at precision manipulation, whereas co-evolving perception tools unlocks fine-grained skills and reduces multi-stage probing (RQ1).}
Across 15 real-robot trials (Fig.~\ref{fig:rq1_realrobot}), Obs2Act outperforms RPent by $40.0$~pp in overall success ($93.3\%$ vs.\ $53.3\%$) and reduces amortized tokens per successful trial by $44.3\%$.
Even after three rounds of accumulating text memory, RPent fails every USB-insertion trial ($0/5$), whereas Obs2Act succeeds in $4/5$ trials.
Text reminders specify \emph{where} to align, yet the VLM still misjudges 3D offsets when depth samples fall inside the recessed slot, whereas \texttt{locate\_port()} ($f^{(1)}\!\rightarrow\!f^{(3)}$) filters slot outliers programmatically and force checks verify socket contact.
On multi-stage tasks where strategic lessons already suffice for completion, consolidating repeated segmentation-to-pose chains into a single call reduces online tokens by $23\%$--$27\%$ and completion time by $11\%$--$31\%$, while USB's higher per-trial tokens reflect complete force-checked insertion rather than early termination.
Text memory therefore aids tasks governed by high-level preconditions, but fails when execution depends on accurate 3D geometry and contact-force verification.

\smallskip
\noindent\textbf{Evolved perception tools improve pre-contact localization and state tracking, but cannot replace reactive contact control (RQ1).}
On RoboDojo (Table~\ref{tab:sim_results}a, $+20.0$~pp overall), outcomes separate clearly by failure mode.
Pose-critical tasks (\emph{Insert tubes} and \emph{Align blocks}) reach $3/3$ and state-dependent \emph{Cover blocks} reaches $1/3$, which raises success-only cost averages by solving harder layouts, whereas \emph{Stack bowls} and \emph{Put bottles} decline owing to grasp slip and clutter collisions.
Tools operating at deliberation turns thus resolve geometric staging prior to contact, whereas rapid contact disturbances still require low-level reactive servoing~\cite{xue2025rdp,he2025foar}.

\begin{figure}[t]
    \centering
    \includegraphics[width=0.78\linewidth]{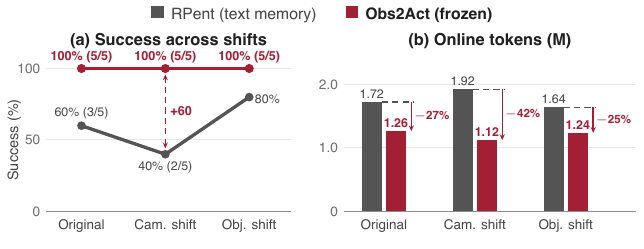}
    \caption{\textbf{Frozen robustness under real-robot breakfast perturbations (RQ2).} Stores ($\mathcal{T}^{*}, \mathcal{M}^{*}$) are frozen after nominal evolution rounds ($n{=}5$ trials per condition). (a) Success rates across scene shifts. (b) Online tokens per trial. Mean elapsed times (RPent vs.\ Obs2Act, over successful nominal runs and all trials under shifts) are $1649$ vs.\ $1137$~s ($-31.0\%$, nominal), $1685$ vs.\ $1250$~s ($-25.8\%$, camera shift), and $1454$ vs.\ $1321$~s ($-9.1\%$, object shift).}
    \label{fig:rq2_perturbations}
\end{figure}

\smallskip
\noindent\textbf{Online computation from live observations keeps frozen perception tools invariant to scene shifts and reusable across tasks (RQ2).}
Under breakfast perturbations (Fig.~\ref{fig:rq2_perturbations}), shifting the camera lowers RPent success to $2/5$ while increasing its token usage ($1.72\text{M}\!\rightarrow\!1.92\text{M}$), whereas Obs2Act maintains $5/5$ across all conditions and cuts tokens by $41.7\%$ under camera shift ($24.8\%$ under object shift).
Text memory remains anchored to the nominal viewpoint and triggers extra exploratory camera queries once perspective changes, whereas Obs2Act's tools recompute 3D poses directly from runtime camera parameters.
On held-out UniVTAC tasks (Table~\ref{tab:sim_results}b), a single frozen patch-normal tool transfers zero-shot to both tube insertion and key extraction, reducing overall tokens by $25.8\%$ and removing RPent's batch variance ($2/5$ vs.\ $5/5$ on key extraction).
Executable perception tools thus capture invariances of local surface geometry rather than memorizing a fixed viewpoint or single task.

\smallskip
\noindent\textbf{Evolved perception tools enable a lighter VLM to solve contact-rich insertion (RQ3).}
On UniVTAC tube insertion (Table~\ref{tab:qwen_results}), where tactile feedback guides insertion direction after visual alignment, Obs2Act improves Qwen3.8 Flash Next success by $60.0$~pp ($0/5$ at $k{=}0$ to $3/5$ at $k{=}3$).
This gain indicates that the lighter executor is bottlenecked less by high-level subtask planning than by multi-turn 3D and tactile interpretation from raw observations, a gap bridged directly by callable perception tools.

\begin{table}[!ht]
\caption{Obs2Act with Qwen3.8 Flash Next on UniVTAC tube insertion (RQ3, seeds 0--4).}
\label{tab:qwen_results}
\centering
\small
\renewcommand{\arraystretch}{1.1}
\begin{tabular*}{\linewidth}{@{\extracolsep{\fill}}l c c r r@{}}
\toprule
Executor configuration & Rounds & Success & Tok. (M) & Time (s) \\
\midrule
Obs2Act (initial Qwen)          & $k{=}0$ & 0/5 (0.0\%)          & --   & --     \\
\textbf{Obs2Act (3-round Qwen)} & $k{=}3$ & \textbf{3/5 (60.0\%)} & 1.09 & 1047.6 \\
\bottomrule
\end{tabular*}
\par\smallskip
\raggedright
Costs cover successful trials only. A dash indicates that no trial succeeded.
\end{table}

\smallskip
\noindent\textbf{Structured Blackboard records preserve failure-attribution and occluded-state cues while cutting handoff context by over $80\%$ (RQ4).}
In offline handoff evaluation on RoboDojo checkpoints (Table~\ref{tab:blackboard_ablation}), combining Blackboard records with the current three camera views matches the raw 10-image history on both failure attribution ($7/7$ vs.\ $2/7$ for current views alone) and occluded red--green--blue uncovering order ($3/3$ vs.\ $0/3$, where current views abstain on all three runs).
At the same time, Blackboard handoff reduces receiver input tokens by $84.1\%$ ($582.1\text{k}\!\rightarrow\!92.5\text{k}$) and $81.2\%$ ($207.5\text{k}\!\rightarrow\!39.0\text{k}$).
Current views alone resolve only static block misalignment (\emph{Align blocks}, $2/2$) and miss temporally extended anomalies including incomplete retraction, post-release toppling, and in-transit slip ($0/5$ across \emph{Insert tubes} and \emph{Cover blocks}).
Retaining raw transcript text alongside current views barely compresses handoff tokens ($-3.1\%$) and still misclassifies an in-transit cover drop as a failed grasp ($6/7$).
Adding fewer than $1\text{k}$ structured record tokens per checkpoint over live views ($92.5\text{k}$ vs.\ $86.0\text{k}$ and $39.0\text{k}$ vs.\ $36.4\text{k}$) thus propagates verification outcomes and pre-occlusion bindings without carrying multi-turn transcripts into downstream subtasks.

\begin{table}[!ht]
\caption{Offline Blackboard handoff ablation on RoboDojo~\cite{chen2026robodojo} checkpoints (GPT-6 Astra, high effort, RQ4). Independent QA sessions evaluate (a) failure-mode and target-object/arm attribution across seven failed trajectories (\emph{Align blocks}, \emph{Insert tubes}, \emph{Cover blocks}), and (b) left/middle/right uncovering order in red--green--blue sequence across three \emph{Cover blocks} runs upon completing all three covers.}
\label{tab:blackboard_ablation}
\centering
\small
\renewcommand{\arraystretch}{1.1}
\begin{tabular*}{\linewidth}{@{\extracolsep{\fill}}l c c r r r@{}}
\toprule
\multicolumn{6}{@{}l}{\emph{(a) Failure anomaly and target attribution across failed trajectories ($n{=}7$ checkpoints)}} \\
\midrule
Handoff input & Mode & Mode+Target & Agree.\ (\%) & Input tok. & $\Delta$ In. \\
\midrule
Raw history + 10 images                 & \textbf{7/7} & \textbf{7/7} & \textbf{100.0} & 582,069 & 0.0\%     \\
History text + current 3 views          & 6/7          & 6/7          & 85.7           & 564,039 & $-3.1\%$  \\
\textbf{Blackboard + current 3 views}   & \textbf{7/7} & \textbf{7/7} & \textbf{100.0} & 92,453  & $-84.1\%$ \\
Current 3 views only                    & 2/7          & 2/7          & 28.6           & 86,027  & $-85.2\%$ \\
\bottomrule
\addlinespace[6pt]
\multicolumn{6}{@{}l}{\emph{(b) Occluded red--green--blue uncovering order on Cover blocks ($n{=}3$ checkpoints)}} \\
\midrule
Handoff input & Exact & Abstain & Acc.\ (\%) & Input tok. & $\Delta$ In. \\
\midrule
Raw history + 10 images                 & \textbf{3/3} & 0/3 & \textbf{100.0} & 207,507 & 0.0\%     \\
\textbf{Blackboard + current 3 views}   & \textbf{3/3} & 0/3 & \textbf{100.0} & 38,989  & $-81.2\%$ \\
Current 3 views only                    & 0/3          & 3/3 & 0.0            & 36,414  & $-82.5\%$ \\
\bottomrule
\end{tabular*}
\par\vspace{2pt}\parbox{\linewidth}{\small \emph{Input tok.}\ sums receiver handoff input tokens across all checkpoints in each panel (cached tokens included), and $\Delta$ In.\ is computed relative to \emph{Raw history + 10 images}. Under \emph{Blackboard}, the receiver reads compact $(g, O, D, A, Y)$ records paired with the current three camera views.}
\end{table}

\setcounter{topnumber}{2}

\section{Limitations}
\label{sec:discussion}

Although our evolved tools integrate vision, tactile, and force feedback for geometric alignment and discrete contact checks, they execute at deliberation turns rather than at low-level servo frequencies.
Consequently, Obs2Act remains constrained on continuous dexterous behaviors, including rapid slip recovery, dynamic force modulation, and in-hand reorientation, where contact states evolve faster than turn-level reasoning.
Coupling evolved perceptual staging tools with high-frequency reactive visuotactile and force controllers~\cite{xue2025rdp,he2025foar} represents a promising direction to address this boundary.

\section{Conclusion}
\label{sec:conclusion}

We presented Obs2Act, an agentic co-evolution framework that separates execution experience into natural-language task strategies and validated, self-checking perceptual tools guided by structured per-subtask Blackboard records.
Across physical and simulated manipulation benchmarks, three evolution rounds outperformed text-only memory on precision and multi-stage tasks, preserved robustness across viewpoint shifts and held-out tasks, raised Qwen3.8 Flash Next from 0/5 to 3/5 on contact-rich insertion, and compressed handoff context by over 80\% without attribution loss.
These results indicate that pairing symbolic strategic memory with programmatic perception provides a practical route toward self-improving embodied agents, while motivating future integration with reactive low-level control.

\bibliographystyle{plainnat}
\bibliography{paper}
\typeout{get arXiv to do 4 passes: Label(s) may have changed. Rerun}
\end{document}